# Syntactic-Semantic Feature Fusion for Entity Extraction in Tunnel Specification Knowledge Graph Construction

**Yafei Sun[a], Xuesong Shen[a,]*, Sisi Zlatanova[b], Khalegh Barati[a], Milad Mousavi[a] and J. Linke[c]**

[a] School of Civil and Environmental Engineering, The University of New South Wales, Sydney, Australia

[b] School of Built Environment, The University of New South Wales, Sydney, Australia

[c] GeoAI, Sydney, NSW 2019, Australia

Emails: yafei.sun@unsw.edu.au, x.shen@unsw.edu.au, s.zlatanova@unsw.edu.au, khalegh.barati@unsw.edu.au, milad.mousavi@unsw.edu.au, j.linke@geoai.au

*Corresponding author

**Abstract:**

*Tunnel specifications contain dense technical knowledge governing infrastructure design and maintenance, yet this knowledge remains largely trapped in unstructured text. Knowledge graphs can organise such regulatory content into a structured, queryable form, but their construction hinges on accurate entity extraction from highly specialised documents. This paper proposes a feature fusion framework for named entity recognition that integrates part-of-speech embeddings with contextual representations from pretrained language model, feeding the combined features into a neural network decoder for sequence labelling. Two fusion strategies—direct concatenation and attention-gated integration—are evaluated. Extracted entities are linked through rule-based relation extraction and stored in a graph database. Experiments on annotated clauses from real-world tunnel specifications covering ventilation, fire safety, and electrical systems show that the attention-gated model achieves a weighted $F_1$ of 86.6%, outperforming the baseline by 2.8 percentage points. Ablation results confirm that syntactic features yield benefits for entity categories prone to ambiguous boundaries.*

## 1 Introduction

Road tunnels rank among the most capital-intensive civil assets, with replacement costs that can reach several hundred million dollars per kilometre [1, 2]. Their safe and efficient operation depends on specification documents that prescribe requirements for ventilation, fire protection, electrical, and control systems throughout the infrastructure lifecycle [3]. In Australia, no single consolidated standard governs tunnel operations. Requirements are distributed across multiple specification series issued by state agencies such as Transport for New South Wales (TfNSW). Practitioners must therefore navigate a fragmented regulatory landscape where critical information is scattered across dozens of documents. During routine operations, engineers who need to verify the requirements for equipment must refer to multiple PDF files, locate the relevant clauses in each, and assemble the relationships among them. The process is both time-consuming and error-prone.

Knowledge graphs (KGs) have emerged as a means of structuring this dispersed regulatory knowledge into a machine-readable form that supports retrieval, compliance checking, and decision support [4, 5]. In the tunnel domain, recent work has explored KG construction for structural design [6], operational hazard management [7], equipment maintenance [3], and shield tunnelling risk analysis [8]. Fu et al. [9] applied Bi-directional Long Short-Term Memory (BiLSTM) to extract entities from heterogeneous tunnel engineering data. These efforts, however, tend to target specific applications and extract only fragmentary knowledge from specifications. A specification-oriented KG, covering multiple tunnel subsystems and preserving the connection structure, has not been reported. Building such a KG would allow engineers to trace a specific requirement all within a single queryable structure.

Domain KGs depend on information extraction to populate their data layer, and named entity recognition (NER), the task of locating and classifying entity mentions, is the critical first step [10]. Across the engineering domain, NER has been applied to bridge inspection reports [11,12], construction safety regulations [13], and water conservancy standards [14]. The dominant paradigm pairs a pre-trained language model with a decoder combining BiLSTM and Conditional Random Field (CRF) [10,15]. Applying this paradigm directly to tunnel specifications, however, introduces difficulties that general-domain models are not designed to handle. Specification clauses are characterised by long noun phrases built from nested modifiers, and entity boundaries are frequently implicit. A phrase such as “minimum basic rating life in accordance with ISO 281” weaves together an Attribute entity and a Reference entity within a single span, and a general-purpose encoder may fail to separate them. The same token can also serve different semantic roles depending on its syntactic position: “IP65” may describe an equipment enclosure rating in one clause and a test acceptance criterion in another. Part-of-speech (POS) tags offer informative syntactic signals that can help resolve such ambiguities. Nouns and proper nouns typically form entity cores, while determiners and prepositions mark boundary transitions. However, in the tunnel domain, existing NER methods still rely on vanilla semantic representations without syntactic augmentation [6,8].

The contributions of this paper are threefold. First, a feature embedding module is developed that fuses BERT contextual semantics with POS embeddings, allowing the model to exploit both lexical meaning and grammatical role when extracting entities from tunnel specification text. Second, two fusion strategies, direct concatenation and an attention-gated mechanism, are compared through controlled experiments, revealing how the balance between syntactic and semantic signals affects extraction accuracy across entity categories. Third, the framework is applied to a multi-system corpus of Australian tunnel specifications, and a queryable KG is constructed in Neo4j from the extracted entities and relations. Section 2 reviews related work. Section 3 details the methodology. Section 4 reports experiments and results, and Section 5 discusses limitations and future directions.

# 2 Literature Review

## 2.1 Engineering KG construction

KGs have been constructed across engineering sectors for safety regulation management [13], maintenance decision support [3] indoor pathfinding [16], and standard compliance checking [14]. The typical workflow follows a top-down paradigm: an ontology defines the schema of entity and relation types, and extraction techniques then fill the data layer [10]. Tunnel-domain KG research has gathered pace in recent years. Ling et al. [6] built a KG for rock tunnel support design by combining rule-based and neural extraction from multi-source texts. Peng et al. [7] targeted operational hazard management in utility tunnels, integrating heterogeneous data sources. Li et al. [8] coupled entity and relation extraction with graph convolutional networks for shield tunnelling risk analysis. These works demonstrate clear practical value, yet each extract only the knowledge fragments relevant to a particular downstream task rather than systematically processing complete specifications. Chen et al. [14] constructed a KG for water conservancy construction safety standards, achieving entity recognition accuracy above 85%. The existing work demonstrates the viability of the NER paradigm for standard documents, but the domain and linguistic characteristics of tunnel specifications differ markedly, where nested modifier structures pose distinct extraction challenges.

## 2.2 Domain knowledge NER

NER encompasses multiple approaches. Rule-based methods, such as the keyword-driven extraction [17], are precise but labour-intensive to maintain. Statistical approaches learn entity patterns from annotated corpora but still rely on hand-crafted features [10]. The BERT-BiLSTM-CRF architecture has become the mainstream for domain NER: BERT provides context-sensitive embeddings, BiLSTM captures sequential dependencies, and CRF enforces structural constraints on the output label sequence. The combination has been deployed in agricultural pest recognition [15], bridge damage identification [12], and aviation safety hazard extraction [18]. Since general-purpose BERT is trained on broad corpora, its representations can underperform on specialised text. Syntactic enhancement injects structural features into the model. Li et al. [19] appended POS tag embeddings to BERT output for geographical phrase extraction and reported stronger boundary detection. Wang et al. [11] encoded dependency parse trees and fused them with word representations for bridge inspection NER under few-shot conditions. Despite these advances, NER methods applied to tunnel specification texts have not incorporated syntactic features and continue to rely on unmodified BERT encodings [6,8].

Based on the above discussion, two gaps stand out. Tunnel-domain KGs remain application-specific and lack comprehensive specification coverage. Entity extraction from tunnel domain texts has not exploited syntactic features.

# 3 Research Methodology

This section introduces the overall NER architecture first; then introduces the components; and the subsequent implementation of relation extraction and KG generation.

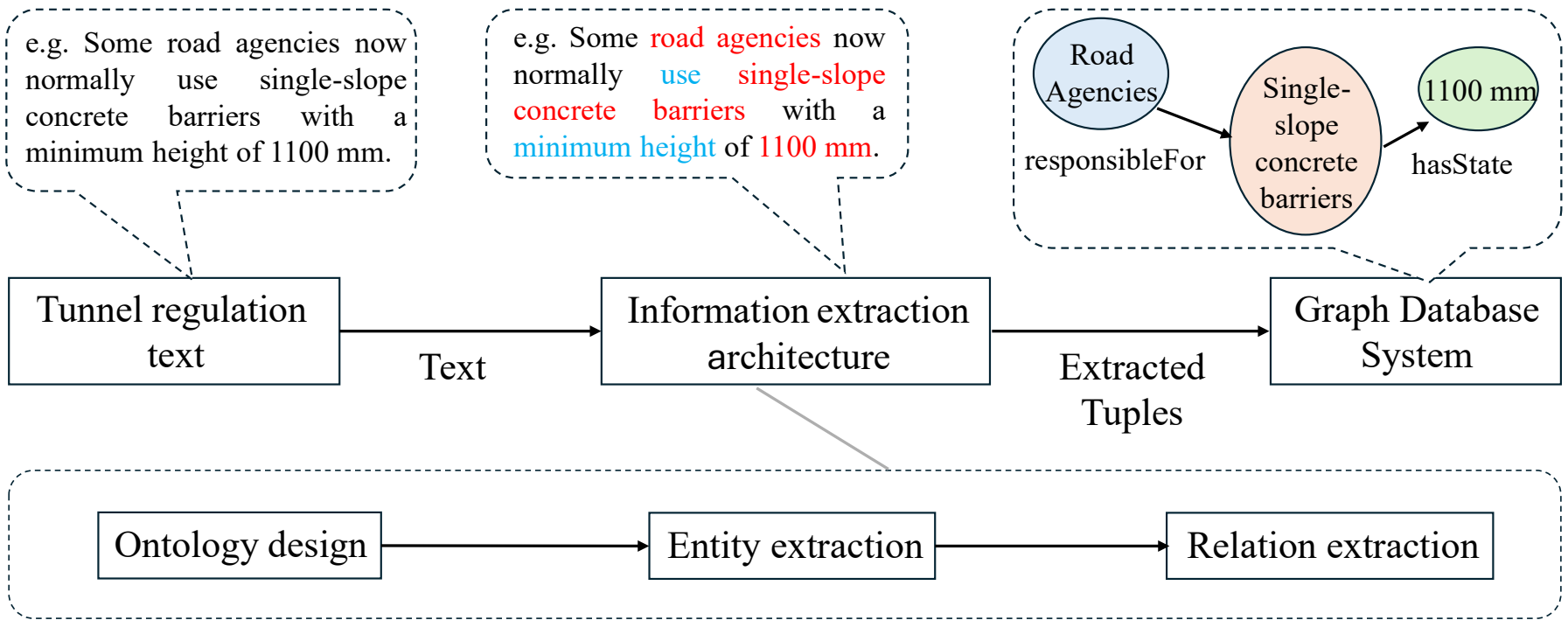

**Fig. 1.** Process of information extraction and graph representation.

## 3.1 Overall Architecture

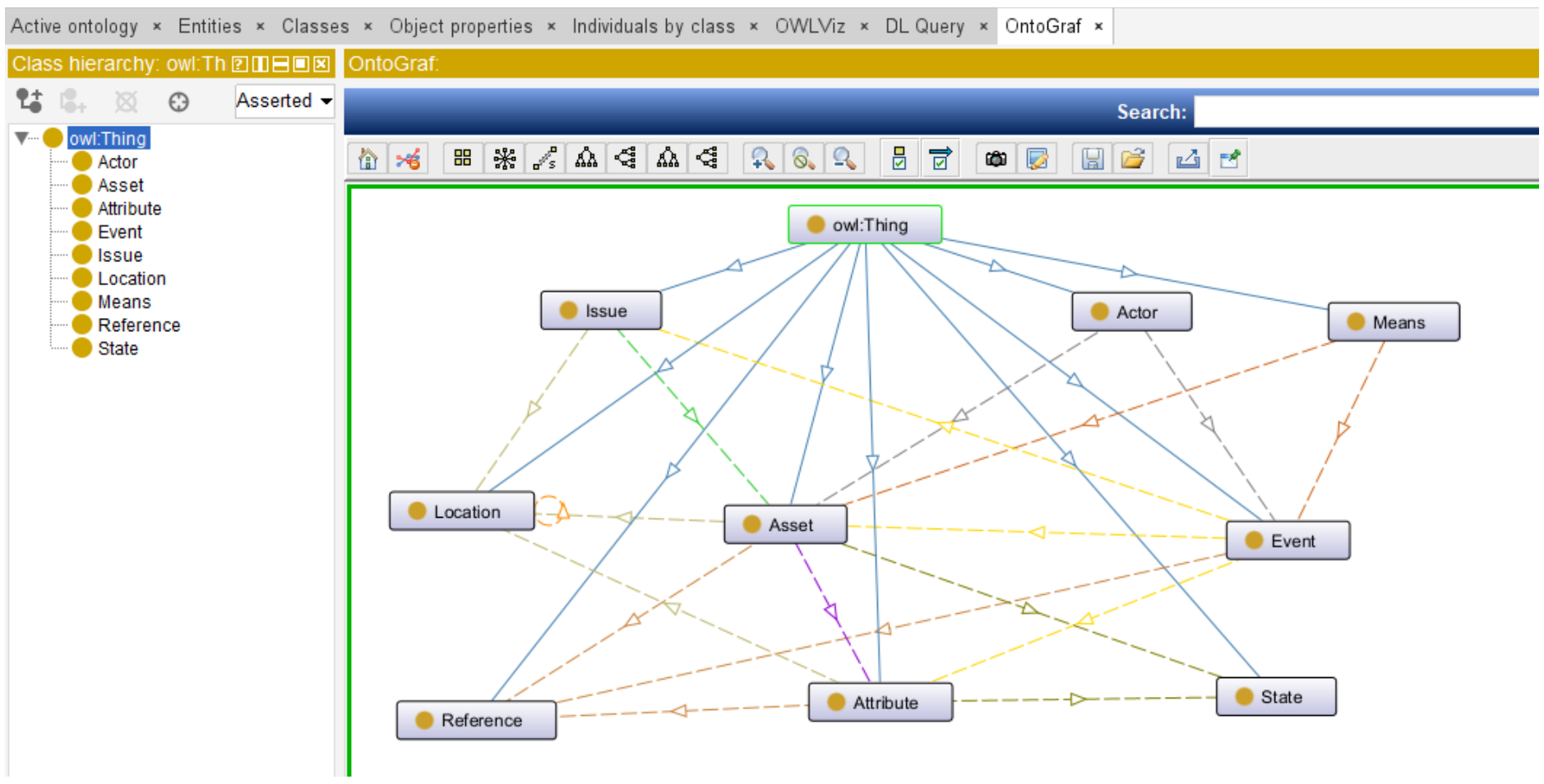

**Fig. 2.** Developed ontology for tunnel specifications.

Fig. 1 shows the overall process of the KG construction framework. The ontology defines the schema of the KG, which was adapted from underground infrastructure ontologies [20,21] and refined to accommodate the technical contents of tunnel specifications. As shown in Fig. 2, nine entity types are included: Actor (organisations and roles), Asset (physical equipment and components), Attribute (quantitative or qualitative properties), Event (processes and tests), Issue (problems and defects), Location (spatial references), Means (methods and instruments), Reference (cited standards and documents), and State (conditions and statuses). Ten relation types, including hasState, hasAttribute, actsOn, referTo, locatedAt, occursOn, responsibleFor, involves, requires, and hasPart, capture the associations among these entities.

## 3.2 Syntactic-semantic feature fusion

The feature extraction module produces a fused token representation that integrates contextual semantics with syntactic cues, as shown in Fig. 3. On the semantic side, BERT-base encodes a tokenised clause into a sequence of context-dependent vectors [15]. BERT can provide broad linguistic coverage, though the distributional properties of tunnel specification text, with its dense technical vocabulary and prescriptive syntax, differ from those of the pre-training data. On the syntactic side, each token is tagged with a POS label using the spaCy English tagger and the resulting tags are mapped to dense vectors through a trainable embedding matrix [19]. In specification text, nouns and proper nouns typically constitute entity cores, while prepositions and conjunctions often signal boundaries between adjacent entities. Without POS, the model must learn this boundary pattern solely from the limited annotated examples.

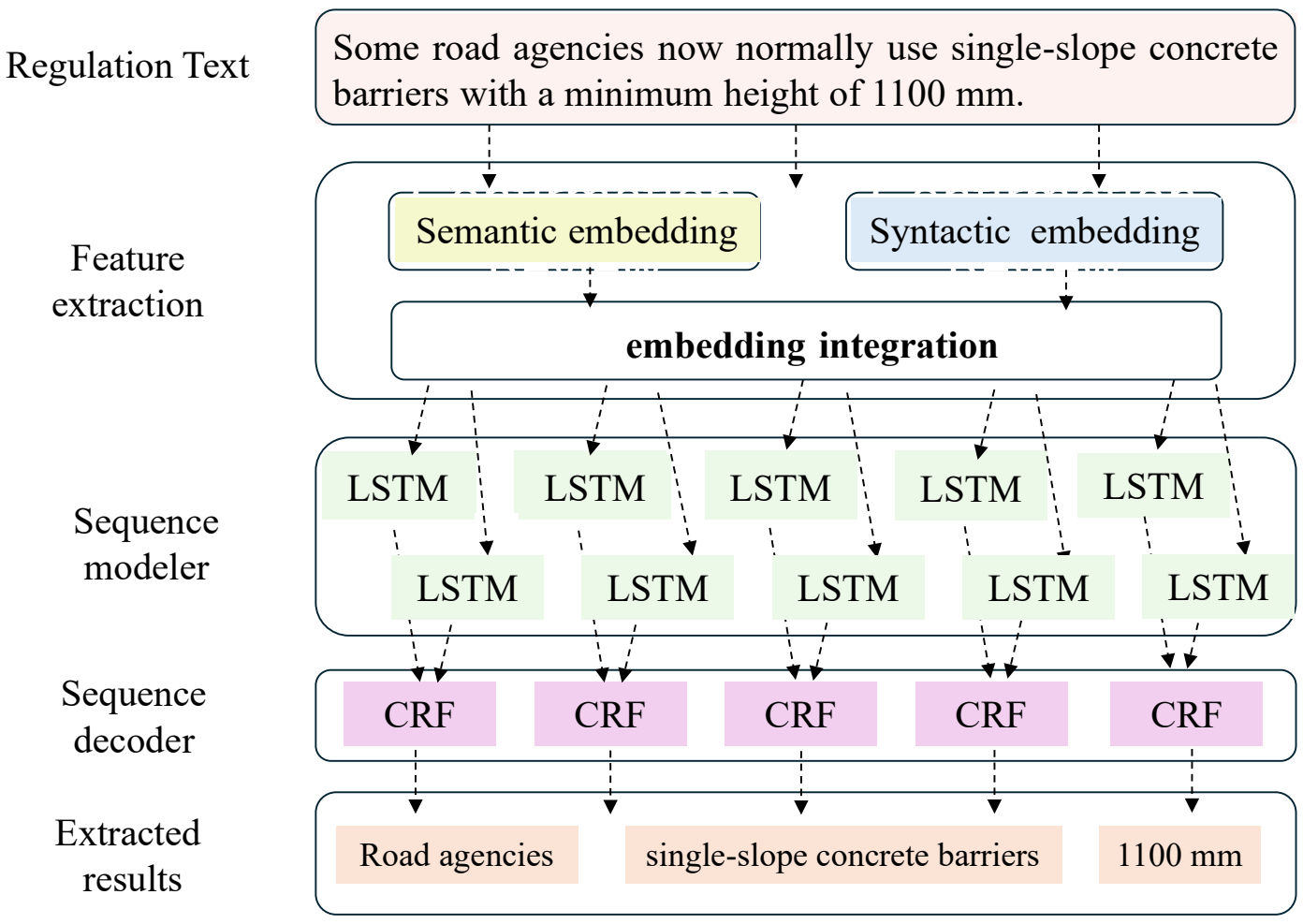

**Fig. 3.** NER architecture integrating syntactic and semantic features.

Two strategies are investigated for combining the two features. Concatenation fusion directly appends the POS vector to the BERT hidden state for each token:

$$z_{i_cat} = [h_i; p_i] \tag{1}$$

where $h_i$ is the BERT hidden state for the *i*-th token, $p_i$ is the corresponding POS tag embedding, and $[;]$ denotes concatenation along the feature dimension. This strategy preserves all information but treating both sources with equal weight. Attention-gated fusion introduces a learned gate that adjusts the contribution on a per-token basis:

$$g_i = \sigma(W_g[h_i; p_i] + b_g) \tag{2}$$

$$z_{i_att} = g_i \odot h_i + (1 - g_i) \odot p'_i \tag{3}$$

where $W_g$ and $b_g$ are learnable parameters of the gating layer, $\sigma$ is the sigmoid function, $\odot$ denotes element-wise multiplication, and $p'_i$ is a linear projection of the POS embedding to match the BERT hidden dimension. At positions where syntactic cues are informative, such as prepositions separating two entities, the gate learns to assign greater weight to the POS signal; within entity spans, where content semantics dominate, it defers to BERT. The gate is trained end-to-end with the rest of the model, so the balance it strikes is optimised for the NER objective.

## 3.3 Sequence labelling

The fused representation sequence is fed to a BiLSTM layer. The forward LSTM reads the sequence left to right, accumulating information about preceding tokens; the backward LSTM reads right to left, capturing subsequent context [11]. Their hidden states are concatenated at each position, encoding the full bidirectional context around each token. The BiLSTM is particularly useful for specification text because entity mentions can span many tokens and their label depends on both preceding and following context. A CRF layer then models label transition constraints. For a label sequence $\mathrm{y} = \{y_1, y_2, \ldots, y_n\}$, the CRF defines:

$$p(y \mid S) = \frac{1}{Z(S)} exp\left(\sum_{i=1}^{n}\left(W_{y_i}^{\top} s_i + T_{y_{i-1},y_i}\right)\right)$$

where $s_i$ is the fused representation from the BiLSTM at position $i$, $\mathrm{W}_{y_i}$ is the emission weight vector for label $y_i$, $T_{y_{i-1},y_i}$ is the transition score from label $y_{i-1}$ to $y_i$, and $Z(S)$ is the partition function. Training maximises the log-likelihood of the gold label sequences. The Viterbi algorithm recovers the highest-scoring label path at inference [18]. The CRF transition matrix is particularly important for specification NER because it encodes hard constraints such as the prohibition of an Asset tag following a Reference tag, filtering out structurally invalid label sequences that a purely local classifier might produce.

## 3.4 KG generation

Relations between entity pairs within the same clause are identified through rule-based matching [14]. Candidate pairs are first filtered by entity type. Association rule support and confidence thresholds filter out incidental co-occurrences. Because specification sentence patterns are relatively constrained, this approach has proven stable and interpretable without requiring annotated relation data. The extracted triples are loaded into a Neo4j graph database. Entities become nodes carrying properties such as type. Relations become directed edges with the original clause text attached for traceability. Cypher queries then enable structured retrieval; for example, MATCH (a:Asset)-[:hasAttribute]->(b:Attribute) WHERE a.name CONTAINS ‘jet fan’ RETURN a, b returns all attributes linked to jet fan entities.

# 4 Experiments and results

This section first introduces the dataset; then analyses the performance of the proposed NER architecture; and then introduces the storage and retrieval of the generated KG.

## 4.1 Dataset

Eight TfNSW tunnel specifications form the experimental corpus, covering different equipment and subsystems. 890 sentences were manually selected and labelled by the authors following the entity schema. Each sentence corresponds to a single clause or sub-clause from the specification body text, excluding tables, figures, and annexure templates. The corpus contains 4,137 entity mentions. Asset (22.4%) and Attribute (15.3%) are the most common categories; Means (5.0%) and State (4.7%) are the least. Five-fold cross-validation was used, with each fold split 8:1:1 into training, validation, and test partitions. BERT-base-uncased served as the semantic encoder (maximum sequence length 256). BiLSTM hidden size was 256 with 0.3 dropout before the CRF layer. AdamW was used with learning rates of 3e-5 (BERT) and 1e-3 (other parameters). Training ran for 30 epochs with early stopping on validation $F_1$.

## 4.2 NER performance

Table 1 shows entity-level precision, recall, and $F_1$ under strict matching. The attention-gated variant reaches $F_1 = 0.866$, a gain of 2.8 percentage points over the baseline. Concatenation fusion also improves performance ($F_1 = 0.855$), indicating that POS features are beneficial under both schemes. The additional 1.1 percentage point margin of the attention gate stems from its ability to up-weight the POS signal at positions where boundary cues matter, notably at prepositions and determiners that separate adjacent entities, while defaulting to BERT within entity spans where semantic content is the primary discriminator. Inspection of the learned gate values confirms this pattern: gate weights for POS features are systematically higher at tokens tagged IN and DT than at tokens tagged NN or NNP. The gate has learned to consult POS features more heavily at boundary-sensitive positions.

Table 1. Overall entity extraction performance.

| Model | Precision | Recall | $F_1$ |
| --- | --- | --- | --- |
| BERT-BiLSTM-CRF (baseline) | 0.833 | 0.843 | 0.838 |
| BERT-POS(concat)-BiLSTM-CRF | 0.851 | 0.859 | 0.855 |
| BERT-POS(attention)-BiLSTM-CRF | **0.862** | **0.870** | **0.866** |

Table 2 breaks down $F_1$ by entity category. In the table, Baseline refers to the standard BERT-BiLSTM-CRF model, and Proposed refers to the attention-gated fusion variant. State (+6), Means (+5), and Attribute (+4) register the largest gains. All three commonly appear as modifiers nested inside longer asset descriptions: state phrases like “fully ducted” or “sealed for life” sit within equipment clauses, and the adjective and participle POS tags help the model separate them from the surrounding text. Actor and Location, which occupy syntactically prominent positions (sentence subjects, prepositional objects), already perform well at baseline, so the marginal benefit of POS features is smaller.

Table 2. Per-category entity extraction performance.

| Category | Actor | Asset | Attribute | Event | Issue | Location | Means | Reference | State |
| --- | --- | --- | --- | --- | --- | --- | --- | --- | --- |
| Baseline | 0.925 | 0.87 | 0.8 | 0.83 | 0.842 | 0.898 | 0.768 | 0.818 | 0.762 |
| Proposed | 0.934 | 0.891 | 0.837 | 0.861 | 0.871 | 0.912 | 0.814 | 0.845 | 0.818 |
| Delta | +0.01 | +0.02 | +0.04 | +0.03 | +0.03 | +0.01 | +0.05 | +0.03 | +0.06 |

As shown in Table 3, existing architectures [14,15,22,23] were re-implemented and evaluated on the same dataset. BERT-CRF trails the baseline by over 4 percentage points, underscoring the importance of sequence modelling. ALBERT-BiLSTM-CRF narrows the gap but still falls short, since ALBERT’s parameter-sharing compresses the representation capacity needed for fine-grained entity typing. Removing one layer of LSTM (BERT-LSTM-CRF) costs about 5 percentage points, confirming that context modelling adds value. The proposed model outperforms every variant. Taken together, the results suggest that syntactic features provide a further refinement that is modest in absolute terms but consistent and targeted at the entity types that matter most for downstream KG quality.

Table 3. Comparative experiments.

| Method | BERT-CRF [22] | BERT-LSTM-CRF [23] | ALBERT-BiLSTM-CRF [14] | BERT-BiLSTM-CRF (baseline) [15] | Proposed BERT-POS(att)-BiLSTM-CRF |
| --- | --- | --- | --- | --- | --- |
| $F_1$ | 0.795 | 0.781 | 0.810 | 0.838 | **0.866** |

## 4.3 KG generation

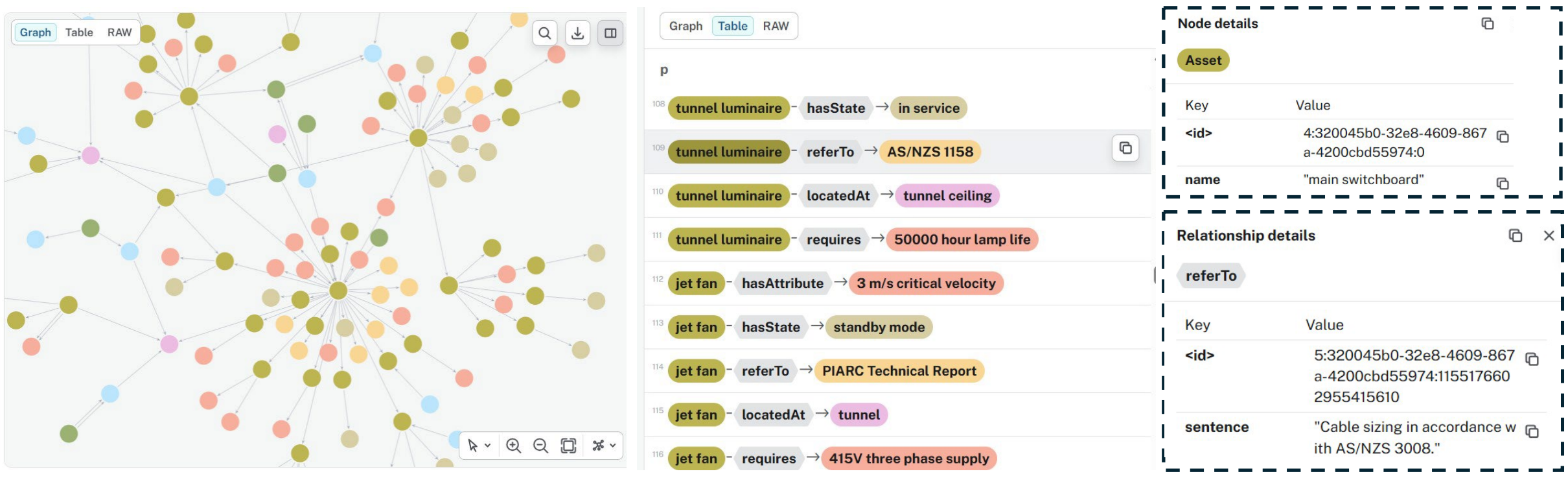

**Fig. 4.** Knowledge graph overview: global graph view (left), relationship listing in table form (centre), and node/relationship property details (right).

Fig. 4 shows the KG stored in Neo4j. Running the full pipeline over all the labelled sentences yielded 4,082 entity mentions and 1,895 relations. The names and categories of entities are stored in node attributes; the original text of the clauses is stored in relation attributes to enable traceability. Queries and analyses of the graph can be performed using the Cypher query language. Fig. 5 demonstrates two representative queries. The first is a multi-hop traversal that retrieves the ventilation subsystem subgraph: starting from Asset nodes of jet fan, the query returned a connected subgraph that captures the equipment, their technical parameters, operational states, installation locations, and referenced standards in a single view. The second is a single-hop attribute query targeting a specific equipment: MATCH (a:Asset)-[r:hasAttribute]->(attr:Attribute) WHERE a.name = 'cross passage door' returns the fire resistance rating together with the source clause stored in the relation attribute, enabling direct traceability from the query result back to the original specification text. Such structured retrieval would allow engineers to receive answers grounded in the relationships of the graph, bridging the gap between unstructured specification text and actionable operational intelligence.

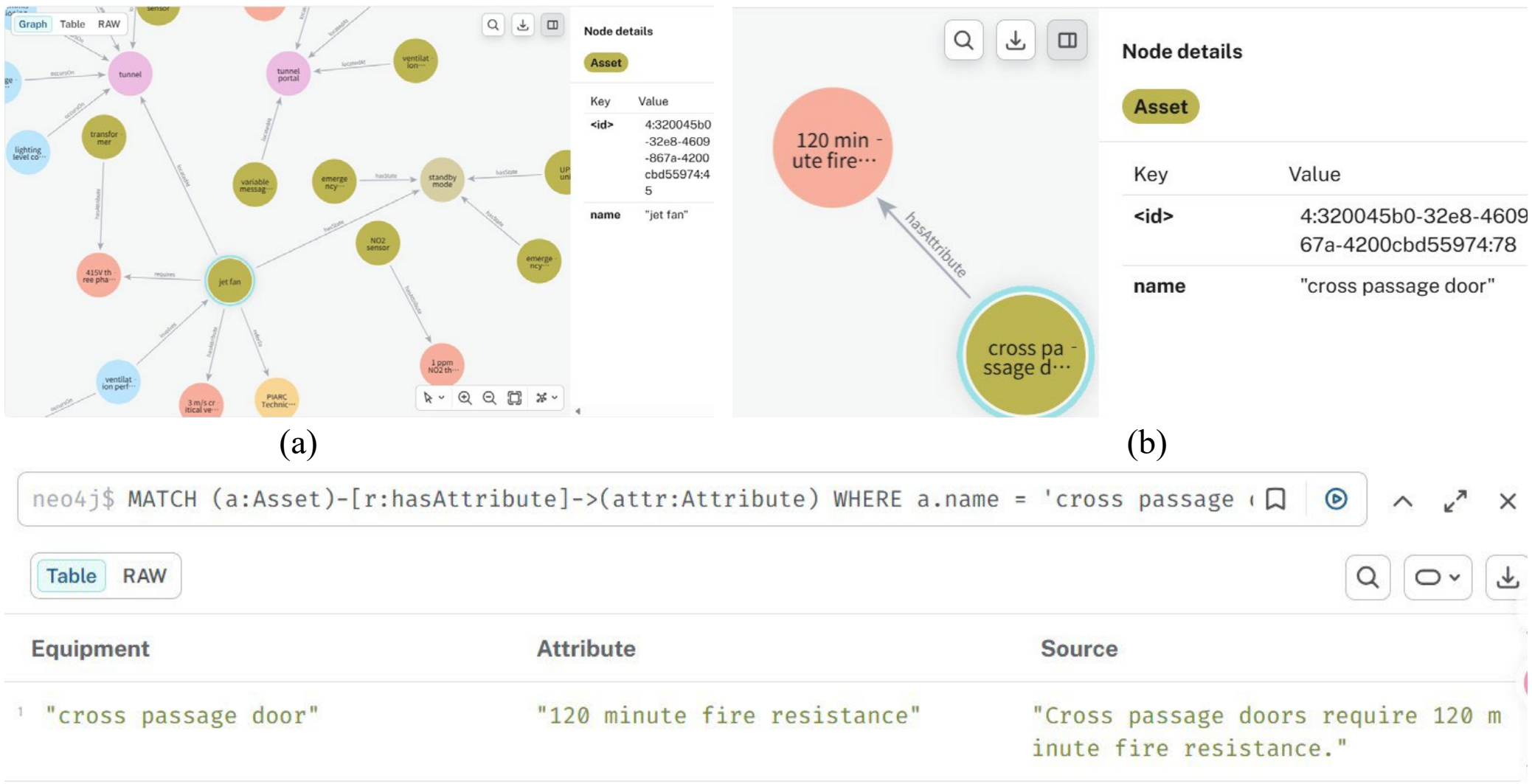

| | Equipment | Attribute | Source |
| --- | --- | --- | --- |
| 1 | "cross passage door" | "120 minute fire resistance" | "Cross passage doors require 120 minute fire resistance." |

(c)

**Fig. 5.** Cypher query examples: (a) subsystem subgraph with node details, (b) single-hop attribute query for cross passage door, (c) tabular result.

# 5 Conclusion

A syntactic-semantic feature fusion framework for entity extraction in tunnel specification KG construction has been presented. Integrating POS tag embeddings with BERT contextual representations and decoding through BiLSTM-CRF, the framework reached a weighted $F_1$ of 0.866 on 890 sentences from eight TfNSW tunnel specifications, exceeding the baseline BERT-BiLSTM-CRF by 2.8 percentage points. The attention-gated fusion variant proved more effective than concatenation, with the largest gains registered for entity types prone to boundary ambiguity: State, Means, and Attribute. Ablation experiments showed that syntactic and semantic features are complementary. The extracted knowledge, stored in Neo4j as 4,082 entities and 1,895 relations, supports structured queries. Future work will explore the integration of the constructed KG with retrieval-augmented generation pipelines to support natural language querying of specification knowledge.